\documentclass[conference,a4paper]{IEEEtran}
\IEEEoverridecommandlockouts
\usepackage{cite}
\usepackage{amsmath,amssymb,amsfonts}
\usepackage{graphicx}
\usepackage{xcolor}
\usepackage{booktabs}
\usepackage{url}
\usepackage{soul}
\usepackage[switch]{lineno}
\usepackage{colortbl}
\usepackage{hyperref}

\definecolor{paperlink}{HTML}{0080AC}
\hypersetup{
    colorlinks=true,
    linkcolor=black,
    citecolor=black,
    urlcolor=paperlink 
}

\newcommand{\revadd}[1]{#1}
\renewcommand{\hl}[1]{#1}
\renewcommand{\linelabel}[1]{}

\begin{document}
\nolinenumbers

\title{\spaceskip=4.8pt\relax \mbox{Multi-Expert Anatomy-Guided Negotiation (MEAG)}\\for Object Detection in Fetal Echocardiography}

\author{
\IEEEauthorblockN{\makebox[0.49\textwidth][c]{Yuyuan Bao}}
\IEEEauthorblockA{\textit{Academy of Artificial Intelligence and Advanced Technology}\\
\textit{Xi'an Jiaotong-Liverpool University}\\
Suzhou, China\\
Yuyuan.Bao23@student.xjtlu.edu.cn}
\and
\IEEEauthorblockN{\makebox[0.49\textwidth][c]{Camilla Fazi}}
\IEEEauthorblockA{\textit{NEUROFARBA; Division of Neonatology}\\
\textit{University of Florence; Careggi University Hospital}\\
Florence, Italy\\
camilla.fazi@unifi.it}
\and[\hfill\mbox{}\par\mbox{}\hfill]
\IEEEauthorblockN{\makebox[0.49\textwidth][c]{Federica Fontanella}}
\IEEEauthorblockA{\textit{Department of Obstetrics and Gynecology}\\
\textit{University Medical Center Groningen}\\
Groningen, The Netherlands\\
f.fontanella@umcg.nl}
\and
\IEEEauthorblockN{\makebox[0.49\textwidth][c]{Netzahualcoyotl Hernandez-Cruz\textsuperscript{*}}}
\IEEEauthorblockA{\textit{Academy of Artificial Intelligence and Advanced Technology}\\
\textit{Xi'an Jiaotong-Liverpool University}\\
Suzhou, China\\
n.hernandezcruz@xjtlu.edu.cn}
\thanks{\textsuperscript{*}Corresponding author.}
\thanks{This work was supported by the Research Development Fund Grant No. RDF-25-01-076.}
}

\IEEEaftertitletext{\vspace{-6pt}}
\maketitle
\AddToHookNext{shipout/foreground}{%
  \put(45,-784){\parbox[t]{505bp}{\normalfont\footnotesize
  \textcopyright~2026 IEEE. Personal use of this material is permitted.
  Permission from IEEE must be obtained for all other uses, in any current or future media,
  including reprinting/republishing this material for advertising or promotional purposes,
  creating new collective works, for resale or redistribution to servers or lists,
  or reuse of any copyrighted component of this work in other works.}}%
}

\begin{abstract}
Fetal echocardiographic object detection is challenging because cardiac structures vary in size, and smaller structures often exhibit low contrast, ambiguous boundaries, and dense spatial overlap. These conditions affect oriented bounding-box (OBB) candidate generation and selection within each class. We propose Multi-Expert Anatomy-Guided Negotiation (MEAG), an object-detection framework that separates candidate generation from candidate selection. MEAG introduces a dual-expert candidate generator combining the original YOLO26m-OBB path and an added detail path. During training, anatomical policy distillation combines teacher decisions with annotations to provide list-wise supervision for a learned arbitrator. During inference, the arbitrator ranks candidates using detector confidence, rotated geometry, and relative anatomical relations, while an evidence-aware safeguard retains the detector-confidence candidate when replacement evidence is insufficient. MEAG was evaluated on 300 four-chamber fetal echocardiograms with 15 annotated classes and compared with six oriented detection methods.\linelabel{abstractResults_starts} \revadd{It achieved a mean mAP$_{50}$ of 0.748, a 6.6\% relative improvement over YOLO26m-OBB (0.702), and increased the mean AP$_{50}$ across the six difficult structures from 0.442 to 0.531 (+20.1\%).}\linelabel{abstractResults_ends} These findings show that combining complementary candidates with anatomical arbitration improves fetal echocardiographic object detection, particularly for structures with weak visual evidence.
\end{abstract}

\begin{IEEEkeywords}
fetal echocardiography; oriented object detection; cardiac structure detection; anatomical relations; knowledge distillation
\end{IEEEkeywords}

\begin{figure*}[!t]
    \centering
    \includegraphics[
        width=\textwidth,
        trim=0 1.5cm 0 0.3cm,
        clip]{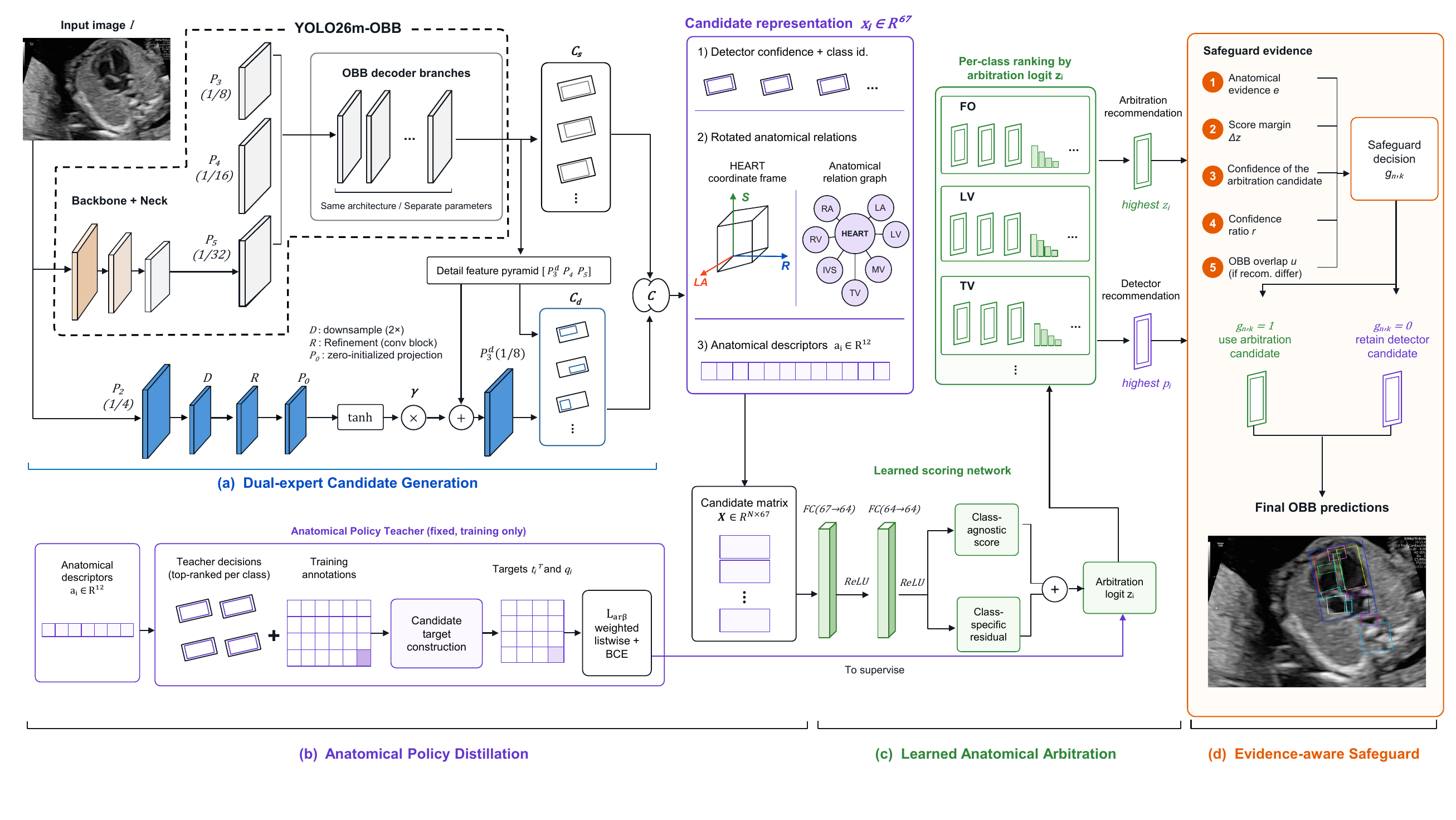}
    \caption{Overview of the Multi-Expert Anatomy-Guided Negotiation (MEAG) framework, comprising four components: (a) Dual-expert Candidate Generation, (b) Anatomical Policy Distillation, (c) Learned Anatomical Arbitration, and (d) Evidence-aware Safeguard.}
    \label{fig:meag_framework}
\end{figure*}

\section{Introduction}
Fetal echocardiography allows structural abnormalities to be identified before birth and supports prenatal counseling, delivery planning, and postnatal care~\cite{HernandezCruz2025FetalEchoReview}. However, interpreting fetal echocardiograms requires expertise, especially when anatomical abnormalities are subtle. Fetal position, operator-dependent image acquisition, and ultrasound artifacts such as speckle noise, acoustic shadowing, and poorly defined boundaries further reduce structural visibility~\cite{Yang2025FetalHeartTracking}. 

\linelabel{candidateMotivation_starts} These challenges motivate automated analysis of fetal cardiac structures. Recent work has addressed standard scan plane detection, segmentation, abnormal cardiac orientation, and video localization~\cite{Baumgartner2017SonoNet,Hurtado2024FetalSegmentation,HernandezCruz2025Dextrocardia,Mishra2025TIERLOC}. Object detection is particularly suitable for our task because it identifies several structures in one image while preserving their locations. However, the detector faces two connected problems. The first is to retain plausible oriented bounding-box (OBB) candidates for structures of different sizes by using feature representations at different resolutions~\cite{Lin2017FPN}. The second is to select the best candidate within each class. Standard selection relies mainly on detector confidence and overlap, although relations between objects can provide additional evidence~\cite{Hu2018RelationNetworks}. \linelabel{candidateMotivation_ends}

To address both problems, we propose Multi-Expert Anatomy-Guided Negotiation (MEAG), an object-detection framework that separates candidate generation from candidate selection. At the framework level, multi-expert negotiation coordinates stable and detail proposal experts through anatomy-guided candidate arbitration. Before candidate selection, a dual-expert candidate generator constructs a richer shared candidate pool from complementary feature representations. During training, anatomical policy distillation combines teacher decisions with training annotations to provide candidate-ranking targets for a learned arbitrator. The learned arbitrator ranks candidates of the same class using detector confidence, rotated geometry, and relative anatomical relations, while a safeguard based on available evidence retains the candidate selected by detector confidence when anatomical support or ranking evidence is insufficient. The contributions are:

\begin{itemize}
    \item A Dual-expert Candidate Generation component that combines the stable proposal expert and detail proposal expert to provide complementary OBB candidates for multi-expert negotiation.
    \item An Anatomical Policy Distillation component that converts teacher decisions and training annotations into list-wise supervision over competing candidates.
    \item A Learned Anatomical Arbitration component that ranks competing candidates using anatomical relations, together with an Evidence-aware Safeguard that retains the candidate with the highest detector confidence.
\end{itemize}

\section{Related Work}

Existing object detectors use different mechanisms to generate and refine candidate OBBs. Oriented R-CNN generates rotated proposals and refines them through an oriented region-of-interest head~\cite{Xie2021OrientedRCNN}. Rotated RetinaNet + KLD uses Gaussian representations of rotated boxes to optimize their positions, scales, and angles~\cite{Yang2021KLD}. Rotated FCOS extends dense anchor-free detection to oriented boxes~\cite{Zhou2022MMRotate}. When applied to fetal echocardiograms, these mechanisms can generate OBB candidates, and some also refine them, but their final selection remains based on detector scores and box geometry rather than on the arrangement of fetal cardiac structures.

Candidate selection is commonly determined by detector confidence and overlap. Non-maximum suppression retains the highest-scoring box and removes strongly overlapping alternatives, relying on detector scores and pairwise overlap rather than agreement with other cardiac structures. For example, Relation Networks showed that appearance and geometric relations between objects can improve recognition and duplicate removal~\cite{Hu2018RelationNetworks}. This provides evidence that candidates need not be considered independently. Yet, Relation Networks learns generic pairwise appearance and geometric relations without encoding the spatial organization of fetal cardiac structures.

These observations motivate our hypothesis that, in fetal echocardiography, an object detector can make better final decisions when candidates from the same class are combined with anatomical spatial relations. This suggests anatomical context is useful for distinguishing competing detections within the same class during candidate selection. The detector choice should be retained when this evidence is insufficient.

\section{Method}
\linelabel{methodOverview_starts}To test our hypothesis, we developed MEAG, a framework that combines four components: (a) Dual-expert Candidate Generation, (b) Anatomical Policy Distillation, (c) Learned Anatomical Arbitration, and (d) Evidence-aware Safeguard (Fig.~\ref{fig:meag_framework}). In component (a), the input $I$ passes through the backbone and neck of the YOLO26m-OBB detector, producing feature maps $P_2$, $P_3$, $P_4$, and $P_5$. The original YOLO26m-OBB decoding branches are retained as a stable reference and applied to $P_3$, $P_4$, and $P_5$ to produce the candidate set $\mathcal{C}_{s}$. A detail path generates $\mathcal{C}_{d}$ by deriving a bounded residual from $P_2$ and injecting it into the original $P_3$ feature to obtain $P_3^d$, while retaining the original $P_4$ and $P_5$ features. The candidate sets, $\mathcal{C}_{s}$ and $\mathcal{C}_{d}$, are united into $\mathcal{C}$ ($\mathcal{C}=\mathcal{C}_{s}\cup\mathcal{C}_{d}$). In component (b), each candidate in $\mathcal{C}$ is represented by a $67$-dimensional feature vector $\mathbf{x}_i\in\mathbb{R}^{67}$, and the candidate representations form the matrix $\mathbf{X}\in\mathbb{R}^{N\times67}$. During training, the Anatomical Policy Teacher's decisions are combined with the training annotations to construct the targets $t_i^{T}$ and $q_i$, which are used to compute the arbitration loss $\mathcal{L}_{\mathrm{arb}}$ for supervising the learned scoring network. In component (c), the candidate matrix $\mathbf{X}$ is processed by two fully connected layers with dimensions $67\!\rightarrow\!64\!\rightarrow\!64$. The resulting representation is passed to both class-agnostic and class-specific scoring heads, and their outputs are summed to obtain the arbitration logit $z_i$ for each candidate. Candidates are then ranked by $z_i$ within each supported class. Within each image-class group, the candidate with the highest $z_i$ provides the arbitration recommendation, while the candidate with the highest detector confidence $p_i$ provides the detector recommendation. In component (d), the two recommendations are compared to produce a decision $g_{n,k}$: the arbitration candidate is used when $g_{n,k}=1$, whereas the detector candidate is retained when $g_{n,k}=0$. The retained candidates form the final OBB predictions.\linelabel{methodOverview_ends}

\subsection{Dual-Expert Candidate Generation}
The dual-expert candidate generation component combines the original YOLO26m-OBB prediction path with an added detail path to provide alternative candidates for structures with weaker visual evidence. The stable proposal expert follows the original YOLO26m-OBB prediction path through $P_3$, $P_4$, and $P_5$, preserving the detector's original OBB candidates across the anatomical classes. These candidates remain in the merged pool as reference candidates for later arbitration.

The detail proposal expert targets small structures and those with faint or incomplete boundaries. It derives a bounded residual from $P_2$ and injects it into the stable $P_3$ feature:
\begin{equation}
\mathbf{F}_{P_3}^{d}=\mathbf{F}_{P_3}^{s}
+\gamma\tanh\!\left(\mathcal{P}_{0}
\left(\mathcal{R}\left(\mathcal{D}(\mathbf{F}_{P_2})\right)\right)\right),
\label{eq:detail}
\end{equation}
where $\mathcal{D}$ is a $3\times3$ convolution with stride $2$. The refinement block $\mathcal{R}$ applies a pointwise convolution, a depthwise convolution, and a second pointwise convolution. The $1\times1$ projection $\mathcal{P}_{0}$ is initialized to zero. Because $\mathcal{P}_{0}$ is zero-initialized, $\mathbf{F}_{P_3}^{d}$ is initially equal to the stable feature $\mathbf{F}_{P_3}^{s}$. The learnable scale $\gamma$ then controls how much information from $P_2$ is added to the stable feature. Both experts use the unchanged $P_4$ and $P_5$ features and structurally identical but separately parameterized OBB decoder branches for class prediction, box regression, and angle prediction.

\linelabel{detailClasses_starts}The stable and detail experts produce the candidate sets $\mathcal{C}_{s}$ and $\mathcal{C}_{d}$, which are merged without box averaging into $\mathcal{C}$. In the final configuration, $\mathcal{C}$ retains both stable and detail candidates for the foramen ovale, cardiac apex, moderator band, tricuspid valve, and interatrial septum, while detail candidates for the remaining classes are filtered out before arbitration. \revadd{Analysis of the validation set identified these five classes as benefiting most consistently from the complementary detail candidates.}\linelabel{detailClasses_ends}

\subsection{Anatomical Policy Distillation}
The dual experts provide a shared pool of complementary candidates, but the pool alone does not determine which candidate should be selected. This component first defines the candidate representation and then describes how anatomical policy distillation supervises learned arbitration. Each candidate is represented using class identity, detector confidence, relative OBB geometry, candidate competition, class-level settings, evidence availability, and anatomical descriptors:
\begin{equation}
\mathbf{x}_i=[\mathbf{e}_{k_i},p_i,\mathbf{g}^{H}_i,
\mathbf{g}^{A}_i,\mathbf{o}_i,\mathbf{m}_i,
\mathbf{v}_i,\mathbf{a}_i]\in\mathbb{R}^{67}.
\label{eq:features}
\end{equation}
For a pool containing $N$ candidates, these representations are stacked to form the candidate matrix $\mathbf{X}\in\mathbb{R}^{N\times67}$. The class indicator $\mathbf{e}_{k_i}$ contains $15$ values, and $p_i$ is the detector confidence. The seven values in $\mathbf{g}^{H}_i$ describe the candidate position, size, and angle relative to HEART. The $24$ values in $\mathbf{g}^{A}_i$ contain center offsets and rotated probabilistic IoU for eight anchors: HEART, both atria, both ventricles, the interventricular septum, and the mitral and tricuspid valves. The three values in $\mathbf{o}_i$ describe competition within the same class and overlap with other classes. The three values in $\mathbf{m}_i$ indicate whether the class uses the detail path, retains stable candidates when detail candidates are present, or permits box refinement. These values are shared by all candidates of the same class and do not encode candidate origin. In the reported model, the first two settings apply to the same five classes and box refinement is disabled. The two evidence values in $\mathbf{v}_i$ record HEART presence and anchor availability, while $\mathbf{a}_i$ contains $12$ anatomical descriptors covering size, containment, spatial relations, and overlap penalties. Relative offsets are calculated in the rotated coordinate frame of the reference OBB. If HEART is absent, the candidate with the largest area provides the geometric reference, and missing anchors use the same reference. The evidence values describe missing anatomical context and support the subsequent safeguard decision. This representation provides the input to learned anatomical arbitration.

\linelabel{supervision_starts}During training, the Anatomical Policy Teacher evaluates the same merged candidate pool using constraints defined for each class and spatial relations to HEART and the anchor structures. The teacher-selected set $\mathcal{C}^{T}$ is matched to $\mathcal{C}$ using the class label and rotated IoU:
\begin{equation}
t_i^{T}=\mathbb{I}\!\left[\exists c_j^T\in\mathcal{C}^{T}:
k_i=k_j^T\land \operatorname{IoU}_{\mathrm{OBB}}
(\mathbf{b}_i,\mathbf{b}_j^T)\geq0.5\right],
\label{eq:target}
\end{equation}
where $t_i^{T}\in\{0,1\}$ denotes the teacher-derived target for candidate $c_i$, $\mathbb{I}[\cdot]$ is the indicator function, and $c_j^T\in\mathcal{C}^{T}$ denotes a candidate selected by the teacher. Thus, $t_i^{T}=1$ when at least one teacher-selected candidate has the same class as $c_i$ and an OBB IoU of at least $0.5$; otherwise, $t_i^{T}=0$. \linelabel{trainingAnnotationRole_starts}Candidates are also matched to the annotated OBBs in the training set. When the teacher and the annotations disagree, the annotation match is used. If the teacher abstains, the candidate with the greatest overlap with an annotated OBB can provide the target. The teacher also abstains when several candidates are equally valid, avoiding an arbitrary preference. This target construction combines structured anatomical comparisons with supervision from the training annotations. For list-wise supervision, candidates from image $n$ that belong to class $k$ form a group $\mathcal{G}_{n,k}=\{c_i\in\mathcal{C}_n:k_i=k\}$. The target weights within each supported group are normalized to form the distribution $\{q_i\}_{i\in\mathcal{G}_{n,k}}$. The negotiator learns to rank competing candidates within each group, matching the inference task of selecting one candidate for each class. \linelabel{trainingAnnotationRole_ends}

The negotiator contains two fully connected layers of width $64$ with ReLU activations. It produces a class-agnostic score and a class-specific residual for each candidate, whose sum gives the arbitration logit $z_i$. Let $\mathcal{S}$ denote the set of supported image-class groups. Training minimizes
\begin{equation}
\mathcal{L}_{\mathrm{arb}}\!=\!
-\!\sum_{(n,k)\in\mathcal{S}}
\sum_{i\in\mathcal{G}_{n,k}}
q_i\log
\frac{\exp(z_i)}
{\sum_{j\in\mathcal{G}_{n,k}}\exp(z_j)}
+\lambda_{\mathrm{BCE}}\mathcal{L}_{\mathrm{BCE}},
\label{eq:loss}
\end{equation}
where $\lambda_{\mathrm{BCE}}=0.03$. The list-wise term teaches relative preferences within each group, and the auxiliary binary cross-entropy uses $t_i^{T}$ to supervise individual candidates. An adaptive factor in $[1.0,1.25]$ is applied when the teacher selects a candidate other than the one with the highest detector confidence, provided that the group contains at least two candidates from a supported cardiac class and the selected-to-maximum confidence ratio does not exceed $0.95$. The factor is determined by the confidence gap and the confidence of the candidate selected by the teacher. The detector and both candidate paths remain frozen during this stage. After training, the teacher is removed and the negotiator is embedded in the detector checkpoint for inference.\linelabel{supervision_ends}

\subsection{Learned Anatomical Arbitration and Evidence-aware Safeguard}
After distillation, learned arbitration ranks candidates within each supported class, and the evidence-aware safeguard determines whether the arbitration recommendation should replace the detector-confidence recommendation. HEART, spine, and descending aorta retain the candidate selected by detector confidence, while MEAG applies learned arbitration to the remaining $12$ classes. For each supported class, MEAG forms an arbitration recommendation and a detector-confidence recommendation:
\begin{equation}
\begin{aligned}
i^{\mathrm{arb}}_{n,k}
&=\arg\max_{i:c_i\in\mathcal{G}_{n,k}} z_i,\\
i^{\mathrm{conf}}_{n,k}
&=\arg\max_{i:c_i\in\mathcal{G}_{n,k}} p_i.
\end{aligned}
\end{equation}
Here, $i^{\mathrm{arb}}_{n,k}$ and $i^{\mathrm{conf}}_{n,k}$ denote the indices of the candidates recommended by the negotiator and detector confidence, respectively, for class $k$ in image $n$. The two recommendations may agree or select different candidates. MEAG does not regress or average a new box at this stage. It selects one of the decoded OBB candidates, so the output remains compatible with the standard YOLO OBB validation and prediction interface.

\linelabel{safeguardThresholds_starts} The safeguard accepts the arbitration recommendation only when the available evidence is sufficient. For a group containing at least two candidates, let $\Delta z$ denote the difference between the two largest arbitration logits, let $r=p_{i^{\mathrm{arb}}_{n,k}}/p_{i^{\mathrm{conf}}_{n,k}}$ denote the confidence ratio, and let $u$ denote the rotated probabilistic IoU between the arbitration and detector-confidence recommendations. The evidence flag $e$ is set to $1$ when HEART and at least one non-HEART anatomical anchor are available with detector confidence of at least $0.05$. The arbitration recommendation is accepted when
\begin{equation}
\begin{aligned}
g_{n,k}=\mathbb{I}[&e=1\land
\Delta z\geq0.02\land p_{i^{\mathrm{arb}}_{n,k}}\geq0.001 \\
&{}\land r\geq0.20\land
(i^{\mathrm{arb}}_{n,k}=i^{\mathrm{conf}}_{n,k}\lor u\geq0.20)].
\end{aligned}
\label{eq:safety}
\end{equation}
These conditions require anatomical context, a clear preference from the negotiator, and sufficient detector support for the selected candidate. If the arbitration and detector-confidence recommendations differ, their rotated probabilistic IoU must also be at least $0.20$. If $g_{n,k}=1$, MEAG uses the candidate recommended by the negotiator. If $g_{n,k}=0$, the safeguard retains the detector-confidence recommendation $i^{\mathrm{conf}}_{n,k}$. Groups containing only one candidate remain unchanged. The detector-confidence recommendation is also retained when HEART or anchor evidence is missing. \revadd{All safeguard thresholds were selected on the validation set and fixed before test evaluation. Across $\Delta z\in\{0.00,0.02,0.05\}$ and $r\in\{0.10,0.20,0.30\}$, validation mAP$_{50}$ ranged from $0.611$ to $0.614$, while mAP$_{50:95}$ ranged from $0.351$ to $0.353$.}\linelabel{safeguardThresholds_ends}

\subsection{Ablation Study}
Table~\ref{tab:ablation} confirms that MEAG benefits primarily from ranking competing candidates rather than enlarging the candidate pool. The no-detail, no-relation, and no-safeguard variants weaken performance, showing the complementary roles of candidate diversity, anatomical context, and conservative replacement.

\linelabel{ablationTable_starts}
\begin{table}[!h]
\caption{Validation-set ablation results. The minus sign indicates removal of the corresponding component from MEAG.}
\label{tab:ablation}
\centering
\footnotesize
\setlength{\tabcolsep}{1pt}
\begin{tabular}{lcccc}
\toprule
Setting
& mAP$_{50}$
& mAP$_{50:95}$
& W-mAP$_{50}$
& W-mAP$_{50:95}$ \\
\midrule
 \textbf{Full MEAG}
& $0.613$ & $0.352$ & $0.360$ & $0.136$ \\
\midrule
 $-$ Learned arbitration
& $0.545$ & $0.333$ & $0.203$ & $0.089$ \\
 $-$ Detail expert
& $0.611$ & $0.352$ & $0.353$ & $0.135$ \\
 $-$ Anatomical relations
& $0.611$ & $0.353$ & $0.355$ & $0.137$ \\
 $-$ Safeguard
& $0.608$ & $0.350$ & $0.350$ & $0.132$ \\
\bottomrule
\end{tabular}
\end{table}
\linelabel{ablationTable_ends}

\section{Experiments}
\subsection{Dataset}
\linelabel{releasedSplit_starts}\hl{We used the open-access FOCUS~\cite{songxiong2025focus} dataset, comprising $300$ images from $217$ participants aged over $18$ years during the second trimester across two medical centers. No new data were collected. The dataset was released with a training/validation/test partition of $200/50/50$ images performed at the participant level. As this study involved the secondary analysis of a publicly available, de-identified dataset, it was deemed exempt from further institutional ethical review.}\linelabel{releasedSplit_ends} The FOCUS images are PNG files with resolutions ranging from $640 \times 392$ to $1137 \times 787$ pixels (mean: $956 \times 655$, SD: $88 \times 74$) and include thorax and heart segmentation masks. \linelabel{annotators1_starts}\hl{To support our study's objectives, we enriched the dataset with bounding boxes for $14$ anatomical structures, in addition to the whole heart:}\linelabel{annotators1_ends} atrioventricular valves offset (AVO), cardiac apex (Apex), descending aorta (DA), foramen ovale (FO), interatrial septum (IAS), interventricular septum (IVS), left atrium (LA), left ventricle (LV), mitral valve (MV), moderator band (MB), right atrium (RA), right ventricle (RV), tricuspid valve (TV), and spine, with corresponding textual descriptions for each structure. \linelabel{annotators2_starts}\hl{Data annotation was conducted by two of our co-authors with clinical backgrounds: one gynecologist with more than $5$ years of experience in fetal ultrasound, and one pediatrician with $7$ years of clinical and cardiological experience, including fetal cardiac imaging.}\linelabel{annotators2_ends}

\subsection{Implementation Details}
\linelabel{evaluationProtocol_starts}We compared MEAG with six oriented detection methods: YOLO11m-OBB~\cite{Ultralytics2024YOLO11}, YOLO11m-OBB + E-IRFS~\cite{Ahmed2025EIRFS}, YOLO26m-OBB~\cite{Jocher2026YOLO26}, Oriented R-CNN~\cite{Xie2021OrientedRCNN}, Rotated RetinaNet + KLD~\cite{Yang2021KLD}, and Rotated FCOS~\cite{Zhou2022MMRotate}. YOLO26m-OBB serves as MEAG's baseline detector. For detector training, all methods used the same data split, a batch size of $8$, a maximum of $150$ epochs, and AdamW with an initial learning rate of $10^{-4}$ and a weight decay of $0.05$. Flips were disabled, while random rotations within $\pm30^\circ$ were applied. YOLO-based models used $640$-pixel inputs with mosaic and mixup disabled. MMRotate models used random resizing to $512$--$768$ pixels with photometric distortion. For MEAG, the detail expert was fine-tuned for $120$ epochs using AdamW with an initial learning rate of $10^{-3}$ and no weight decay. The negotiator was trained for $400$ epochs while the detector and candidate paths remained frozen. \linelabel{checkpoint_starts}Checkpoints were selected on the validation set using mAP$_{50:95}$ for the Ultralytics models and native mAP$_{50}$ for the MMRotate models. \revadd{For YOLO26m-OBB, mAP$_{50}$ and mAP$_{50:95}$ selected the same checkpoint. For MEAG, the negotiator checkpoint with the highest weighted candidate top-hit rate was selected. This criterion measures how often the highest-ranked candidate in each validation image-class group matches a positive target.}\linelabel{checkpoint_ends} YOLO models used official pretrained OBB weights and MMRotate models used ImageNet-pretrained ResNet-50 backbones. \linelabel{wMapDefinition_starts}We report weak-structure mean average precision (W-mAP$_{50}$ and W-mAP$_{50:95}$), computed over \revadd{the six classes with the lowest YOLO26m-OBB AP$_{50}$ on the validation set:} FO, Apex, MB, TV, AVO, and IAS. \revadd{This set was fixed before test evaluation and used for all methods.}\linelabel{wMapDefinition_ends} \revadd{After native non-maximum suppression, predictions from the three MMRotate models were converted to the same $(x,y,w,h,\theta)$ representation as the YOLO outputs. All final predictions were then assessed against the same test annotations using the Ultralytics $8.4.60$ OBB evaluator, retaining each method's native prediction process while applying a common matching and metric implementation.}\linelabel{evaluationProtocol_ends}

\section{Results and Discussion}

\linelabel{mainResults_starts}\revadd{As shown in Table~\ref{tab:method_comparison}, MEAG achieved the highest values across all six reported metrics among the compared methods. These results indicate improvements in both overall detection and average performance on difficult structures.}\linelabel{mainResults_ends}

\begin{table}[!h]
\caption{Test-set comparison with other methods.}
\label{tab:method_comparison}
\centering
\scriptsize
\setlength{\tabcolsep}{1.06pt}
\begin{tabular}{lcccccc}
\toprule
Method & P & R & mAP$_{50}$ & mAP$_{50:95}$ & W-mAP$_{50}$ & W-mAP$_{50:95}$\\
\midrule
 YOLO11m-OBB
& $0.691$ & $0.709$ & $0.703$ & $0.362$ & $0.409$ & $0.127$\\

 YOLO11m-OBB+E-IRFS
& $0.719$ & $0.736$ & $0.721$ & $0.372$ & $0.452$ & $0.144$\\

 YOLO26m-OBB
& $0.701$ & $0.675$ & $0.704$ & $0.396$ & $0.449$ & $0.165$\\

 Oriented R-CNN
& $0.665$ & $0.742$ & $0.710$ & $0.370$ & $0.435$ & $0.150$\\

 Rot. RetinaNet+KLD
& $0.693$ & $0.691$ & $0.702$ & $0.353$ & $0.483$ & $0.149$\\

 Rot. FCOS
& $0.659$ & $0.724$ & $0.696$ & $0.348$ & $0.464$ & $0.135$\\

 \textbf{MEAG (ours)}
& $\textbf{0.745}$ & $\textbf{0.774}$ & $\textbf{0.750}$ & $\textbf{0.403}$ & $\textbf{0.539}$ & $\textbf{0.180}$\\
\bottomrule
\end{tabular}
\end{table}

\linelabel{seedRobustness_starts} \revadd{Results over ten runs (i.e., $10$ seeds) in Table~\ref{tab:robustness} show that MEAG achieved consistent improvements over the baseline (YOLO26m-OBB), with mean gains of $0.046$, $0.006$, $0.089$, and $0.015$ for mAP$_{50}$, mAP$_{50:95}$, W-mAP$_{50}$, and W-mAP$_{50:95}$, respectively ($95\%$ CIs reported in Table~\ref{tab:robustness}).}\linelabel{seedRobustness_ends} Mean mAP$_{50}$ increased from $0.702$ to $0.748$ ($+6.6\%$), while mean W-mAP$_{50}$ increased from $0.442$ to $0.531$ ($+20.1\%$). All $95\%$ confidence intervals for the reported gains remain above zero, supporting consistent improvements across the repeated runs.

\begin{table}[!h]
\caption{Average and standard deviation results from ten runs.}
\label{tab:robustness}
\centering
\scriptsize
\setlength{\tabcolsep}{5.06pt}
\begin{tabular}{lccc}
\toprule
Metric & YOLO26m-OBB & MEAG & Gain ($95\%$ CI) \\
\midrule
 mAP$_{50}$ & $0.702\pm0.006$ & $0.748\pm0.004$ & $+0.046$ ($0.044$, $0.049$) \\
 mAP$_{50:95}$ & $0.396\pm0.001$ & $0.402\pm0.001$ & $+0.006$ ($0.006$, $0.008$) \\
 W-mAP$_{50}$ & $0.442\pm0.020$ & $0.531\pm0.021$ & $+0.089$ ($0.084$, $0.093$) \\
 W-mAP$_{50:95}$ & $0.162\pm0.008$ & $0.177\pm0.007$ & $+0.015$ ($0.013$, $0.017$) \\
\bottomrule
\end{tabular}
\end{table}

\begin{figure}[!h]
    \centering
    \includegraphics[width=1\columnwidth]{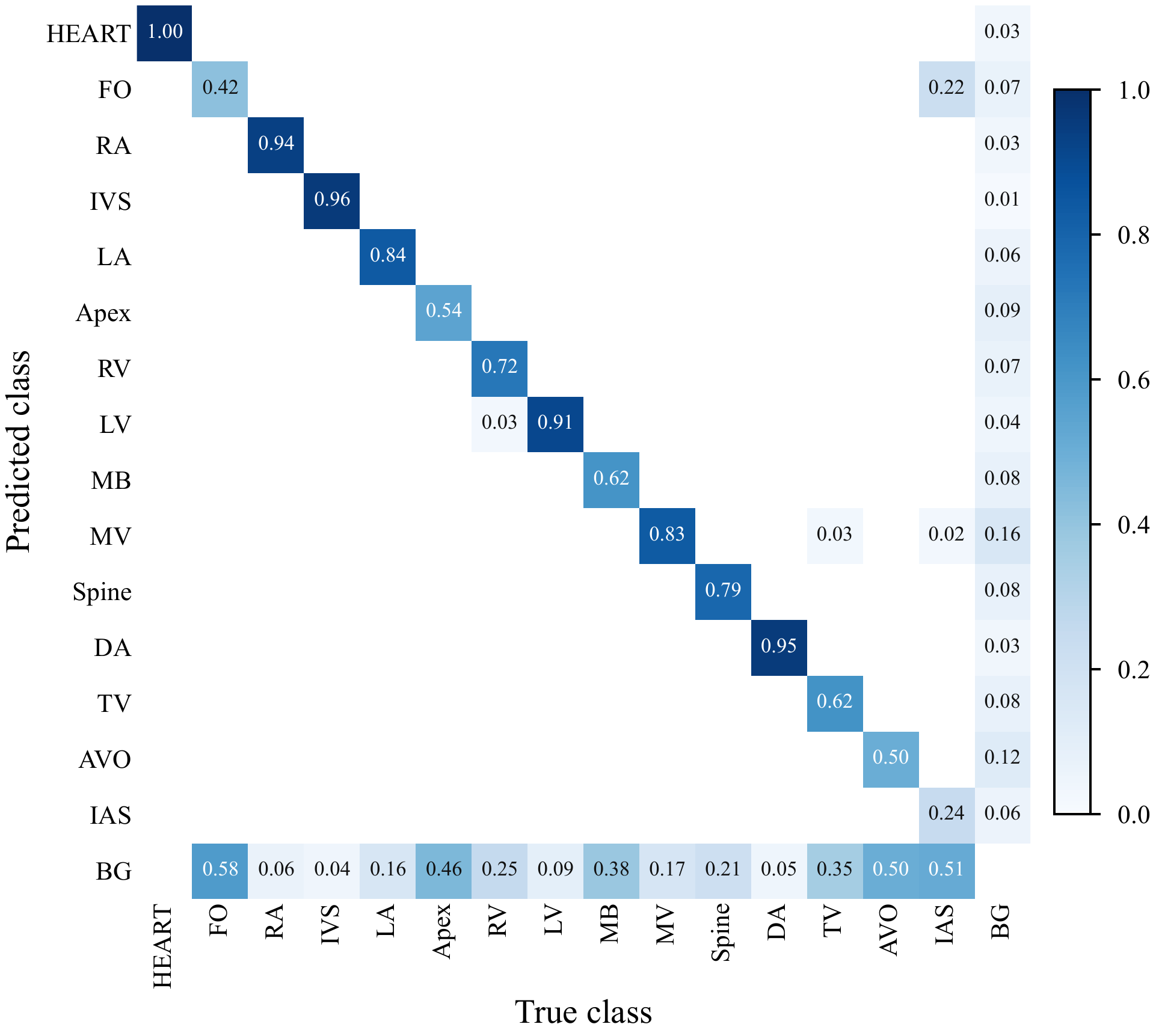}
    \caption{Test-set confusion matrix of MEAG at a confidence threshold of $0.10$ and a rotated IoU threshold of $0.45$. BG denotes background.}
    \label{fig:confusion_matrix}
\end{figure}

The confusion matrix in Fig.~\ref{fig:confusion_matrix} shows high classification accuracy for most structures, with errors dominated by missed detections (background predictions: BG) rather than incorrect anatomical assignments, suggesting robust inter-class discrimination but reduced sensitivity for challenging structures.

Table~\ref{tab:difficult_structures} shows that MEAG improves five of the six difficult structures. Substantial AP$_{50}$ gains are observed for Apex ($+0.129$), Moderator band ($+0.114$), Tricuspid valve ($+0.160$), and Interatrial septum ($+0.217$), whereas AVO shows a decline of $0.157$.

\begin{table}[!h]
\caption{Per-class AP$_{50}$ for the six difficult structures.}
\label{tab:difficult_structures}
\centering
\setlength{\tabcolsep}{1.5pt}
\begin{tabular}{l
                r@{\hspace{8.75pt}}
                r@{\hspace{8.75pt}}
                r}
\toprule
Structure & YOLO26m-OBB & MEAG & $\Delta$ \\
\midrule
 Foramen ovale (FO) & $0.535$ & $0.616$ & $+0.081$ \\
 Cardiac apex (Apex) & $0.453$ & $0.582$ & $+0.129$ \\
 Moderator band (MB) & $0.303$ & $0.417$ & $+0.114$ \\
 Tricuspid valve (TV) & $0.593$ & $0.753$ & $+0.160$ \\
 Atrioventricular valves offset (AVO) & $0.373$ & $0.216$ & $-0.157$ \\
 Interatrial septum (IAS) & $0.435$ & $0.652$ & $+0.217$ \\
\bottomrule
\end{tabular}
\end{table}

\begin{figure*}[!t]
    \centering
    \includegraphics[width=1\textwidth]{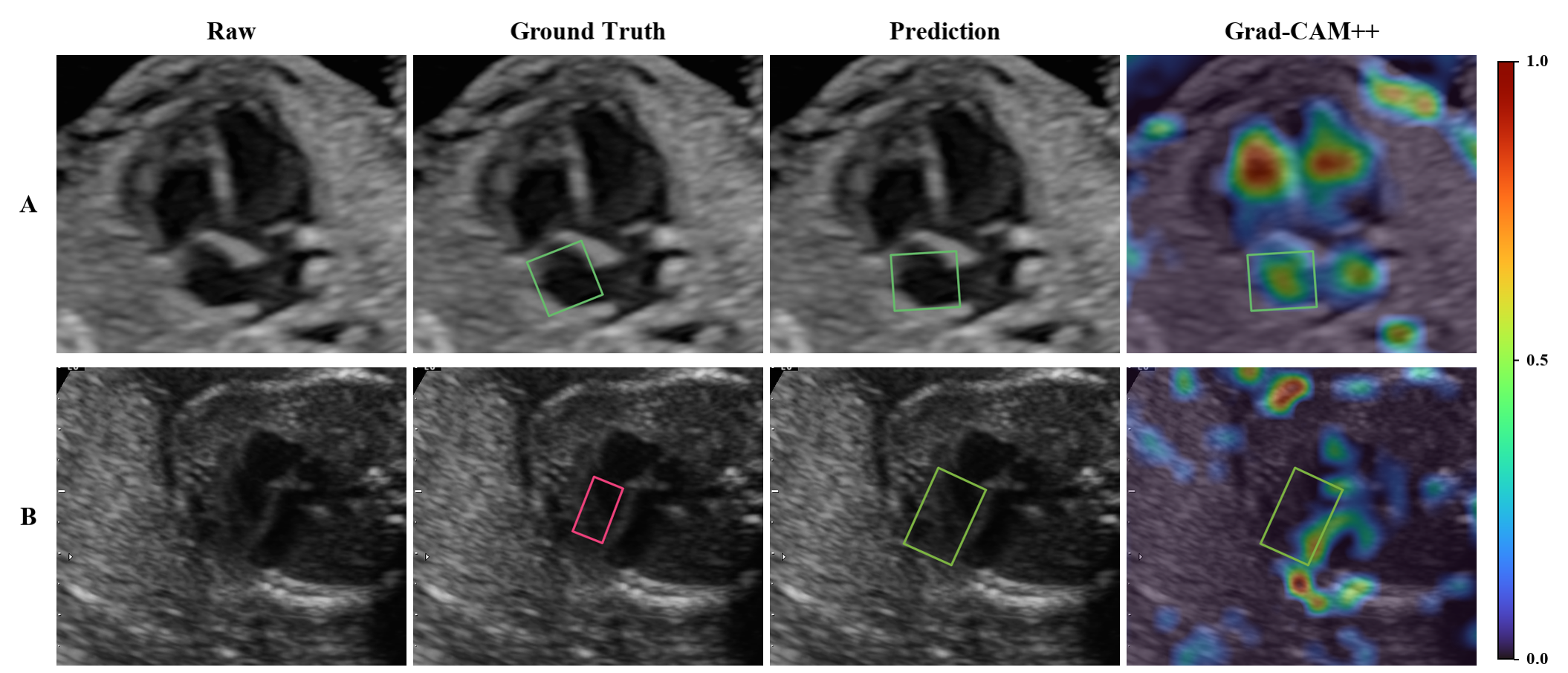}
    \caption{Examples illustrating MEAG performance for individual cardiac anatomical structures. (A) Successful prediction of the right atrium (RA) in \revadd{image $300$}, showing the raw ultrasound image, ground-truth annotation, predicted bounding box, and corresponding Grad-CAM++ activation map. (B) Failure case for the right ventricle (RV) in \revadd{image $274$}, where MEAG misclassified it as the left ventricle (LV) despite localizing the relevant cardiac region.}
    \label{fig:gradcam}
\end{figure*}

In Fig.~\ref{fig:gradcam}~(A), MEAG correctly localizes the right atrium (RA) and predicts the correct class with a confidence score of $0.905$. The corresponding Grad-CAM++ activation shows a focused response within the predicted RA region. In Fig.~\ref{fig:gradcam}~(B), the predicted box overlaps the right ventricle (RV), but is classified as the left ventricle (LV) with a confidence score of $0.128$. The activation remains around the ventricular region, illustrating the visual similarity between the two structures.

This study has several limitations. MEAG performs arbitration independently within each predicted class and does not modify candidate class labels. Therefore, it cannot relabel a candidate assigned to the wrong class, as shown by the RV--LV error in Fig.~\ref{fig:gradcam}~(B). MEAG also selects among decoded OBBs without refining their centers, dimensions, or angles. This limitation is reflected in the smaller improvement in mean mAP$_{50:95}$, from $0.396$ for YOLO26m-OBB to $0.402$ for MEAG in Table~\ref{tab:robustness}. The safeguard uses the same evidence thresholds for all supported classes and therefore cannot adapt its acceptance rule to individual classes. The decrease for AVO shows that MEAG does not improve every structure. \linelabel{efficiencyTradeoff_starts}\revadd{On a single NVIDIA RTX 3090 in FP32 with a batch size of $1$ and $640$-pixel inputs, the complete MEAG pipeline requires $25.85$ ms per image, corresponding to $38.7$ FPS, while retaining real-time inference capability despite its higher computational cost.}\linelabel{efficiencyTradeoff_ends} Furthermore, the evaluation used $300$ normal second-trimester four-chamber images from one dataset; generalization to abnormal hearts, other views, and independent cohorts remains untested.

\section{Conclusion}
We presented MEAG, an anatomy-guided framework for object detection that utilizes an OBB candidate pool and learns to select among competing candidates. On the FOCUS test set, MEAG achieved the highest values across all six reported metrics among the compared oriented detectors, with clear improvements for difficult cardiac structures. The ablation study identified learned anatomical arbitration as the primary contributor to performance. Together, complementary candidate generation and learned anatomical arbitration improve fetal echocardiographic object detection, particularly for subtle anatomical structures. Future work will investigate class-aware candidate relabeling and box refinement, and evaluate MEAG on abnormal hearts, additional views, and independent cohorts. Our code is available at: \href{https://github.com/YuyuanBaoEnzoBowen/MEAG}{https://github.com/YuyuanBaoEnzoBowen/MEAG}.

\bibliographystyle{IEEEtran}
\bibliography{references}

\end{document}